\documentclass[table,dvipsnames]{ncu}   % Option "twocolumn" available

\usepackage{silence}
\usepackage{amsthm}
\usepackage{nicefrac}
\usepackage{mathrsfs}
\setcitestyle{numbers}
\usepackage{dsfont}
\usepackage{upgreek}
\usepackage{gensymb}
\usepackage{doi}
\usepackage{algorithm}
\usepackage{algpseudocode}
\usepackage{listings}

\usepackage{array}
\usepackage{makecell}
\usepackage{adjustbox}
\usepackage{tabularx}
\usepackage{diagbox}
\usepackage{longtable}
\usepackage{siunitx}
\usepackage{wrapfig}
\usepackage{float}
\usepackage{enumitem}

\usepackage{pifont}
\usepackage{fontawesome5}
\usepackage{bbding}
\usepackage{xspace}
\usepackage{textcomp}
\usepackage{epigraph}

\newlength\savewidth

\newcolumntype{x}[1]{>{\centering\arraybackslash}p{#1pt}}
\newcolumntype{y}[1]{>{\raggedright\arraybackslash}p{#1pt}}
\newcolumntype{z}[1]{>{\raggedleft\arraybackslash}p{#1pt}}

\theoremstyle{plain}

\theoremstyle{definition}

\theoremstyle{remark}

\usepackage{newfloat}
\usepackage{xcolor}
\usepackage{upquote}
\DeclareFloatingEnvironment[name=Code, placement=tbp, fileext=lol]{codeblock}

\definecolor{pygkeyword}{HTML}{007020}
\definecolor{pygstring}{HTML}{4070A0}
\definecolor{pygcomment}{HTML}{60A0B0}
\definecolor{pygname}{HTML}{06287E}
\definecolor{pyglineno}{RGB}{128,128,128}

\lstdefinestyle{pycode}{
    language=Python,
    basicstyle=\ttfamily\scriptsize,
    keywordstyle=\color{pygkeyword}\bfseries,
    stringstyle=\color{pygstring},
    commentstyle=\color{pygcomment}\itshape,
    emph={torch,math,F,self}, emphstyle=\color{pygname},
    numbers=left,
    numberstyle=\ttfamily\scriptsize\color{pyglineno},
    numbersep=4pt,
    xleftmargin=10pt,
    breaklines=true, breakatwhitespace=false,
    postbreak=\mbox{\textcolor{pyglineno}{$\hookrightarrow$}\space},
    showstringspaces=false, upquote=true,
    columns=fullflexible, keepspaces=true,
    tabsize=4,
}

\definecolor{goodgreen}{HTML}{009000}
\definecolor{badred}{HTML}{ea4335}

\title{Progressive Spatial-to-Semantic Visual Token Pruning for Efficient VLM Inference}

\author[1]{Huy-Hoang Vo}
\author[1]{Quoc-Viet Nguyen}
\author[1]{Khanh-Duy Nguyen}
\author[1]{Min-Te Sun}
\author[2]{Kazuya Sakai}
\author[3]{Wei-Shinn Ku}

\affiliation[1]{Department of Computer Science and Information Engineering, National Central University, Taiwan }
\affiliation[2]{Department of Computer Science, Tokyo Metropolitan University, Japan}
\affiliation[3]{Department of Computer Science and Software Engineering, Auburn University, USA}
\abstract{
Pruning visual tokens before the decoder reduces prefill costs, but
encoder salience only indirectly reflects a patch's importance to the
answer. We find that a ridge scorer trained on the dense model's answer-loss
gradients can identify answer-sensitive patches from image features
alone. We also find that patch sensitivity varies across questions
about the same image, and that refining a fixed candidate set for
the target question helps the model answer more accurately. These findings motivate Progressive Spatial-to-Semantic
Pruning (Ps$^2$P), a two-stage method for visual token pruning. Before the decoder, the ridge scorer selects spatially
distributed patches, which absorb similar neighbors through gated merging.
At an intermediate decoder layer, text-to-visual attention selects a
question-specific subset. On LLaVA-1.5-7B, Ps$^2$P cuts FLOPs by 70.6\% and prefill KV-cache
storage by 73.5\% and achieves the best average
performance among the compared pruning methods with 88.9\% fewer visual tokens per decoder layer on average than the dense model,
retaining 95.8\% of dense-model performance across seven benchmarks.
}

\ncudata[Correspondence]{Huy-Hoang Vo (\email{hoangvohuy851@gmail.com}), \\
\ncudataindent{Correspondence}Min-Te Sun (\email{msun@csie.ncu.edu.tw})}
\date{\today}
\preprint{Preprint}

\begin{document}

\maketitle

\section{Introduction}
Vision--language models (VLMs) process visual tokens alongside text
prompts for visual question answering, text reading, and multimodal
reasoning~\cite{liu2023visual,liu2024improved,singh2019textvqa,lu2022learn}.
LLaVA-1.5 represents a $336 \times 336$ image with 576 visual tokens,
and higher-resolution inputs can require
thousands~\cite{liu2024improved,yang2025visionzip}. These long sequences
increase attention and feed-forward computation during prefill and
enlarge the key--value (KV) cache used during
generation~\cite{chen2024fastv,yang2025visionzip}. Pruning before the
decoder reduces these costs from the first layer, but it requires
choosing which patches to keep before the decoder's attention can
indicate where to look for the answer.

Existing methods make this choice at different points. VisionZip
compresses the visual sequence before the decoder~\cite{yang2025visionzip},
while FastV and SparseVLM use attention within the decoder to rank
visual tokens~\cite{chen2024fastv,zhang2025sparsevlm}. N\"uwa combines
early spatial selection with text-guided refinement inside the
decoder~\cite{huang2026nuwa}. Its first stage uses encoder salience to
choose the representatives that the second stage can inspect
individually. Encoder salience, however, gives only an indirect
measure of how sensitive the VLM's answer is to a patch. We ask
whether the dense VLM's own answer-loss gradients can provide a
better signal for learning which patches to preserve.

The answer also depends on what is asked. For the same image, a
question about a truck's color directs attention to the truck, while
a question about leaves on the ground calls for evidence elsewhere.
An image-only selector must leave room for either question. We
therefore develop Progressive Spatial-to-Semantic Pruning (Ps$^2$P)
around two decisions. Before the decoder, a lightweight ridge scorer
uses image features to select spatially distributed candidates and
gated local merging incorporates similar neighbors. The scorer learns
offline from the dense VLM's patchwise answer-loss gradients, so it
can rank a new image without computing gradients at inference. At an
intermediate decoder layer, attention from the target question
determines which candidates remain for the later layers.

Our contributions are as follows.
\begin{itemize}
    \item We show that a ridge scorer trained on the dense VLM's
answer-loss gradients retains more gradient mass than encoder [CLS]
attention or projected feature norms under the same spatial rule.
Controlled mask swaps between questions about the same image also
show that matching the pruning mask to the target question improves
answer accuracy.

    \item We introduce Ps$^2$P, which combines image-only spatial
    selection and gated local merging before the decoder with
    attention-based, question-conditioned pruning during prefill.

    \item We evaluate Ps$^2$P on LLaVA-1.5-7B and LLaVA-NeXT-7B.
    On LLaVA-1.5-7B, it retains 95.8\% of dense-model performance
    across seven image-understanding benchmarks at $B=64$ which shows 70.6\% fewer FLOPs and 73.5\% less prefill
    KV-cache storage. For visual grounding, Ps$^2$P reduces the mean visual-token count per
decoder block by 77.8\% at $B=128$ while retaining 86.4\% of dense-model
performance on average across seven RefCOCO-series splits.
\end{itemize}

\section{Related Work}

\subsection{Large Vision-Language Models}

Large vision--language models (VLMs) connect a vision encoder to a
language model through a cross-modal interface~\cite{liu2023visual,li2023blip2}. LLaVA-1.5 projects image
patch features into the language model's embedding space, and LLaVA-NeXT
supports higher-resolution inputs through image
tiling~\cite{liu2024improved,liu2024llavanext}. When the decoder processes
visual and text tokens in a single sequence, longer visual inputs
increase attention and feed-forward computation during prefill and
expand the key--value cache used during generation.

\subsection{Visual Token Reduction in VLMs}

Before the decoder, VisionZip uses vision-encoder attention to select
dominant tokens and merges similar contextual tokens~\cite{yang2025visionzip}.
VisPruner retains salient tokens based on encoder attention and uses
feature similarity to remove redundant tokens~\cite{zhang2025vispruner}.
Both methods shorten the visual sequence from the first decoder layer
using signals derived from the image. Within the decoder, FastV uses
early-layer attention to identify tokens to prune~\cite{chen2024fastv},
PyramidDrop (PDrop) prunes at successive depths using scores from the
final instruction token~\cite{xing2025pyramiddrop}, and SparseVLM
selects visually relevant text tokens to score visual tokens and
recovers information from discarded tokens~\cite{zhang2025sparsevlm}.
These methods use interactions between text and vision to guide
selection after the sequence has entered the decoder.
N{\"u}wa uses encoder salience for early patch selection and similarity
to pooled text features for decoder refinement~\cite{huang2026nuwa}.
Different questions about the same image can require different patches,
yet the decoder can only select from the candidates retained before
decoding. This raises the question of whether encoder cues such as [CLS]
attention preserve enough relevant patches across questions.  Ps$^2$P ties early
selection to the VLM's answer loss by training an image-only ridge
scorer on patchwise gradient norms. At an intermediate decoder layer,
Ps$^2$P refines the retained set using text-to-visual attention for the
current question.

\section{Preliminary Analysis}
\label{sec:preliminary-analysis}

Pre-decoder methods use visual cues to compress the input early,
while decoder-side methods can draw on interactions between image
and text tokens. To understand how these signals can work together,
we first compare how much of the dense model's summed patchwise
answer-loss gradient norms different image-only scorers retain.
We then examine when attention rankings become sensitive to the
question and whether using the target question to refine the
retained set improves answer accuracy.

\begin{figure}[htbp]
  \centering
  \includegraphics[width=0.95\linewidth]{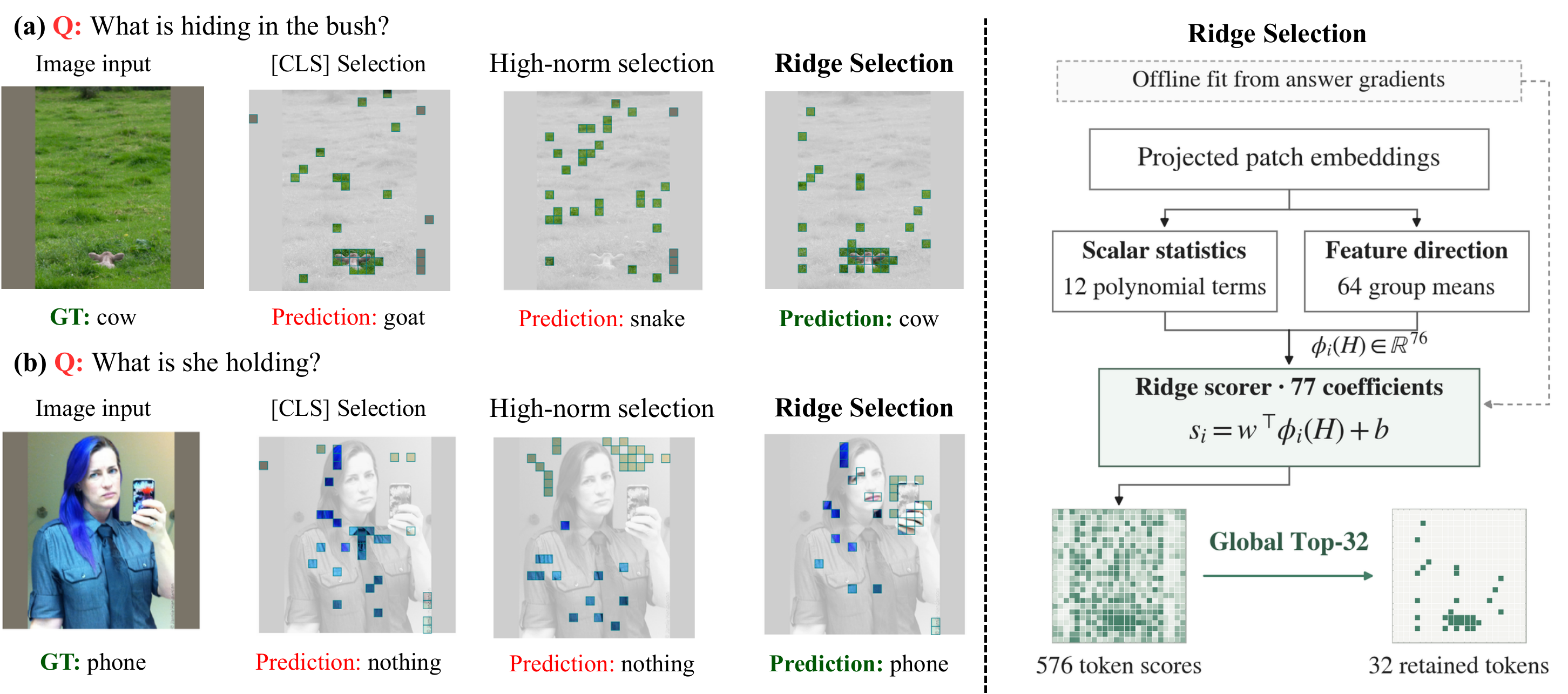}
  \caption{Global top-32 selection by [CLS] attention, feature norm, and
  Ridge with merging and Stage~2 disabled. Colors mark retained patches.}
  \label{fig:prelim-stage1-examples}
\end{figure}

\subsection{Image-Only Scoring and Answer-Loss Sensitivity}
\label{sec:prelim-stage1}

Can image features alone identify patches to which the dense VLM's
answer loss is sensitive? For image $I$ and question $q$, we measure
the local sensitivity of projected patch embedding $h_i$ by
$g_i(I,q)=\|\nabla_{h_i}\mathcal{L}_{\mathrm{ans}}(I,q)\|_2$
following gradient-based sensitivity analysis~\cite{baehrens2010explain,molchanov2019importance}.
We use normalized gradient norms as offline targets to train a ridge
scorer on 5\% of LLaVA-665K~\cite{liu2024improved}. The $\ell_2$
penalty in ridge regression helps stabilize coefficient estimates
when patch descriptors are correlated. At inference, the scorer
ranks patches from image features alone.

Fig.~1 compares ridge with encoder [CLS] attention and projected
feature norm under global top-32 selection. In the second example,
ridge retains patches covering the phone in the woman's hand, and the
model answers correctly. Table~1 evaluates the same three scorers
under a shared spatial rule: each selects one patch per cell and
fills the remaining slots by global rank. For a selected set $S$, we
measure the fraction of gradient mass retained as
$\sum_{i\in S}g_i(I,q)/\sum_{i=1}^{576}g_i(I,q)$.
Ridge retains the largest fraction on all four benchmarks at every
tested budget, exceeding [CLS] attention by 4.3--9.6 percentage
points.

\begin{table}[t]
\centering
\caption{Mean answer-loss gradient retention (\%) under a shared spatial
selection rule.
Best scores within each benchmark and budget are bolded.}
\label{tab:gradient_retention}
\footnotesize
\setlength{\tabcolsep}{3pt}
\begin{tabular*}{\linewidth}{@{\extracolsep{\fill}}l*{9}{c}@{}}
\toprule
& \multicolumn{3}{c}{$K_1=80~(13.9\%)$}
& \multicolumn{3}{c}{$K_1=104~(18.1\%)$}
& \multicolumn{3}{c}{$K_1=160~(27.8\%)$} \\
\cmidrule(lr){2-4}
\cmidrule(lr){5-7}
\cmidrule(lr){8-10}
Benchmark
& [CLS] & Norm & Ridge
& [CLS] & Norm & Ridge
& [CLS] & Norm & Ridge \\
\midrule
VQAv2
& 28.6  & 7.4  & \textbf{34.3}
& 36.6  & 7.8  & \textbf{43.8}
& 51.1  & 10.1 & \textbf{59.5} \\
RefCOCO+ val
& 19.1 & 5.1 & \textbf{26.4}
& 23.8 & 5.6 & \textbf{32.3}
& 35.6 & 8.2 & \textbf{45.2} \\
RefCOCOg val
& 19.8 & 5.0 & \textbf{27.1}
& 24.8 & 5.6 & \textbf{33.4}
& 37.2 & 7.9 & \textbf{46.7} \\
GQA
& 24.4 & 7.3 & \textbf{28.7}
& 31.2 & 7.8 & \textbf{36.6}
& 45.2 & 10.3 & \textbf{51.7} \\
\bottomrule
\end{tabular*}
\end{table}

\begin{figure}[t]
  \centering
  \includegraphics[width=0.95\linewidth]{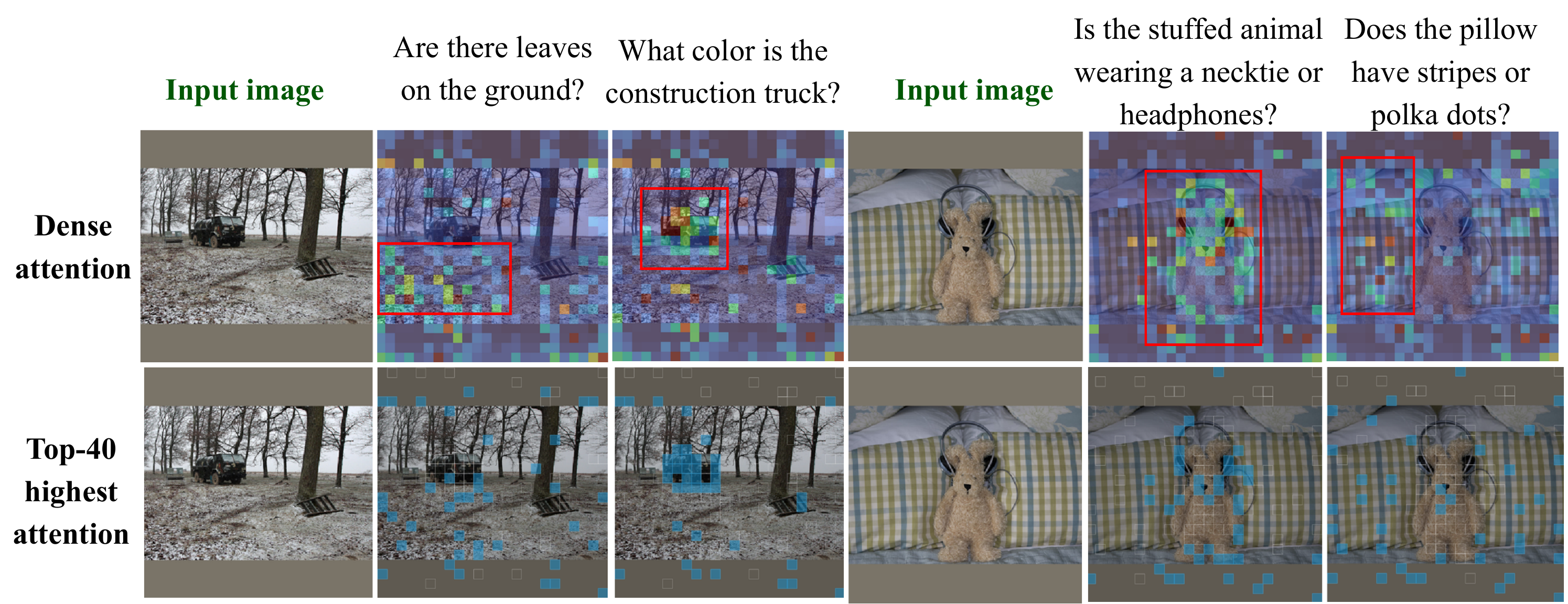}
  \caption{Question-conditioned patch selection. The top row shows
  dense attention averaged over heads and post-image prompt positions
  and normalized over 576 patches. The bottom row shows the top 40
  patches for each question from the same 104 Stage~1 candidates.}
  \label{fig:prelim-prompt-selection}
\end{figure}

\subsection{Question-Conditioned Selection Across Layers}
\label{sec:prelim-stage2}

\begin{figure}[t]
  \centering
  \includegraphics[width=0.95\linewidth]{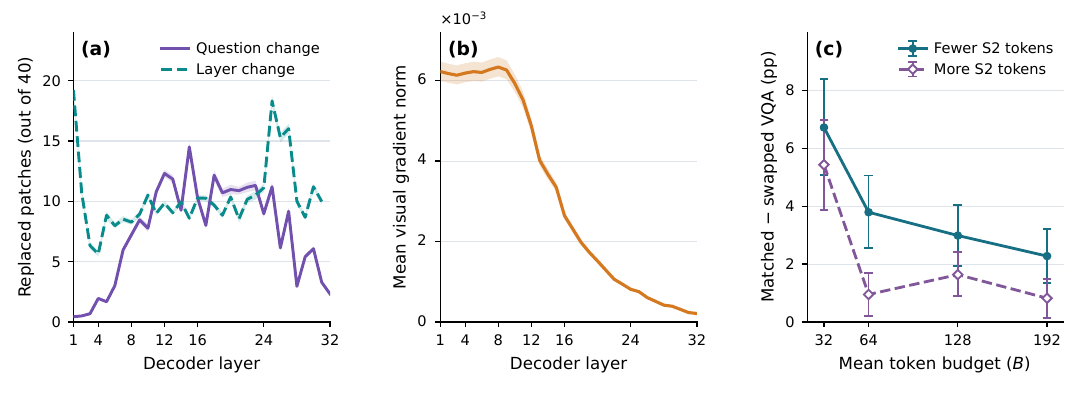}
  \caption{(a) Top-40 attention-ranked patch replacements ($40-|A\cap A'|$)
after changing the question or advancing one block with the question fixed.
(b) Mean per-patch answer-loss gradient norm at each block input.
(c) VQAv2 accuracy gain of matched over swapped masks for two
Stage~2 allocations per budget. Error bars show 95\% confidence
intervals for the gain.}
  \label{fig:prelim-selection-depth}
\end{figure}

Stage~1 selects the same candidates for every question about an image.
To examine how patch sensitivity varies with the question, we define
$T_{40}$ as the 40 patches with the largest answer-loss gradient norms.
Across 8,288 pairs of distinct questions about the same VQAv2 validation
image~\cite{goyal2017making}, the two $T_{40}$ sets share a median of
13 patches, with an interquartile range of 7--20. This suggests
retaining a broader candidate set in Stage~1 so that different
questions can draw on different patches.

Fig.~2 illustrates how text-to-visual attention selects different
subsets from the same Stage~1 candidates. To examine when attention
becomes sensitive to the question, we track the 40 highest-ranked
patches across decoder layers with all 576 visual tokens retained.
Fig.~3(a) shows that changing the question replaces more patches at
intermediate layers than at early layers. Fig.~3(b) shows that the
answer loss remains sensitive to visual states at these depths.

To test whether this question dependence matters for accuracy, we compare two pruning masks for each image--question pair in a 20\% subset of the VQAv2 validation set. At the same intermediate layer, we derive one mask from the
target question and the other from a different question about the
same image. With merging disabled, we apply both masks to the same
Stage~1 candidates and target-question hidden states. Fig.~3(c)
shows that the matched mask improves accuracy across all eight
pruning schedules. For $104 \rightarrow 40$, accuracy rises from
69.43\% with the swapped mask to 73.22\% with the matched mask.

% Replace Section 4 with this fragment. Requires amsmath and amssymb.
% In the existing framework figure, use this caption and add the label below.
% \caption{Overview of Progressive Spatial-to-Semantic Pruning (Ps$^2$P).
% Stage~1 forms $K_1$ visual inputs by selecting Ridge-ranked spatial anchors,
% filling remaining slots by global score, and merging similar patches within
% each cell. After decoder block~12, Stage~2 retains the $K_2$ visual states with
% the highest mean attention from post-image prompt text. All text tokens are
% retained.}
% \label{fig:ps2p_framework}
%
% Reproducibility details to recover from the implementation include the exact
% polynomial basis and target normalization, the two fit coefficients, and the
% rule used to select each cosine threshold on the calibration set.

\section{Proposed Method}
\label{sec:ps2p_method}

\begin{figure}[t]
  \centering
  \includegraphics[width=0.95\linewidth]{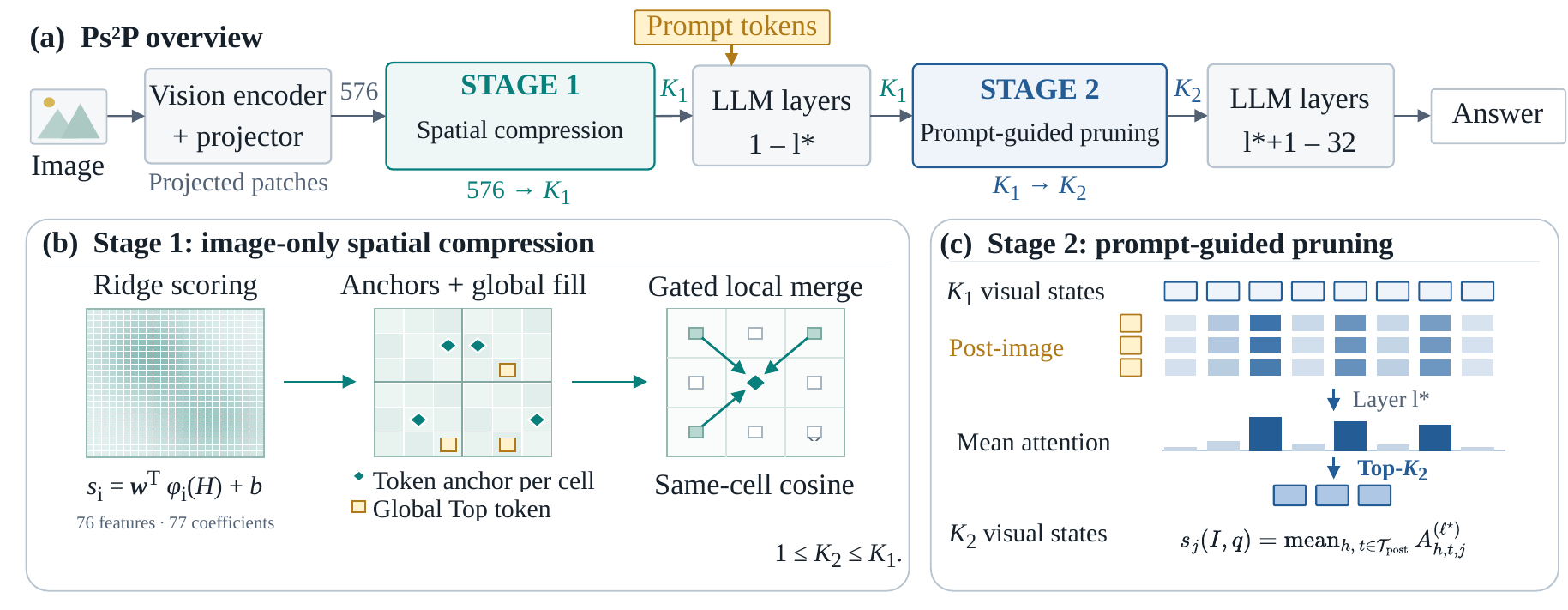}
  \caption{(a) Ps$^2$P compresses $N$ projected patches to
$K_1$ representatives, then to $K_2$ visual states. (b) Stage~1 uses ridge scores for spatial anchor selection
and global ranking, followed by gated local merging. (c) Stage~2 retains the top $K_2$ states by mean prompt
attention after block $\ell^\star$.}
  \label{fig:ps2p_framework}
\end{figure}

The findings in Section~\ref{sec:preliminary-analysis} motivate the
two-stage Ps$^2$P framework shown in Fig.~\ref{fig:ps2p_framework}. Before the decoder,
Stage~1 uses an image-only ridge scorer to select spatially
distributed representatives. It then merges unselected patches into
representatives in the same spatial cell when their features are
sufficiently similar. After decoder block~$\ell^\star$, Stage~2
ranks the retained visual states by text-to-visual attention from
the current question and keeps the highest-ranked states.

Let $\{\mathbf h_i\}_{i=1}^{N}$ denote the projected visual patch
embeddings, each associated with a spatial position. Stage~1
partitions these positions into $M$ nonempty spatial cells and
retains at least one representative per cell, so its budget
satisfies $M \leq K_1 \leq N$. The first $\ell^\star$ decoder
blocks process $K_1$ visual tokens each, and the remaining blocks
process $K_2 \leq K_1$ visual tokens each. All backbone weights
remain frozen.

\subsection{Image-Only Spatial Compression}
\label{sec:ps2p_stage1}

In Fig.~4(a), Stage~1 reduces the $N=576$ projected patch embeddings
of LLaVA-1.5 to $K_1$ representatives before they enter the decoder.
As shown in Fig.~4(b), each spatial cell contributes one anchor,
and the remaining slots are filled by the highest-scoring unselected
patches across the image. Gated local merging then incorporates
similar neighbors from the same cell into each representative.
\paragraph{Ridge scoring.}
The left grid in Fig.~4(b) shows the score assigned to each patch
from image features alone. For projected patch embedding $\mathbf h_i$,
let $n_i=\max(\|\mathbf h_i\|_2,10^{-9})$ and
$\mathbf u_i=\mathbf h_i/n_i$. Let $\bar{\mathbf u}$ be the mean of
the $\mathbf u_i$, normalized using the same norm floor. We describe
each patch by its magnitude $n_i$, its directional dissimilarity
from the image mean $1-\mathbf u_i^\top\bar{\mathbf u}$, and its
channel peakiness $\|\mathbf h_i\|_\infty/n_i$. We floor each value
at $10^{-6}$ before taking its logarithm, standardize each descriptor
across patches with a standard deviation floor of $10^{-6}$, and
clip the result to $[-3,3]$. The three descriptors, their squares
and cubes, and their pairwise products give 12 features. We add the
mean of each of 64 equal, contiguous channel groups of $\mathbf u_i$,
standardized using fitting-set statistics. The resulting descriptor
$\boldsymbol\phi_i(I)\in\mathbb R^{76}$ gives the ridge
score~\cite{hoerl1970ridge}
\begin{equation}
r_i(I)=\mathbf w^\top\boldsymbol\phi_i(I)+b.
\label{eq:ps2p_ridge_score}
\end{equation}

\paragraph{Offline gradient supervision.}
We learn the scoring map in Fig.~4(b) from the dense VLM's
answer-loss gradients using 5\% of eligible image-bearing
conversations in LLaVA-665K~\cite{liu2024improved}. For each reference
or greedy-generated answer, we differentiate the mean content-token
negative log-likelihood with respect to the projected patch
embeddings. We divide each patch's gradient norm by the image mean
floored at $10^{-30}$, apply $\log(1+x)$, and standardize across
patches. Averaging these values over answers gives the target
$y_{e,i}$ for patch $i$ of example $e$.

Let $\epsilon_{e,i}=r_i(I_e)-y_{e,i}$ and let
$\bar\epsilon_{e,G(i)}$ denote the mean residual in the spatial cell
$G(i)$ containing patch $i$. On the fitting set $\mathcal E$, we
minimize
\begin{equation}
\begin{aligned}
\mathcal J(\mathbf w,b)={}&
\frac{1}{|\mathcal E|N}\sum_{e\in\mathcal E}\sum_{i=1}^{N}
\left[\epsilon_{e,i}^{2}
+\lambda_{\mathrm{cell}}
 \big(\epsilon_{e,i}-\bar\epsilon_{e,G(i)}\big)^2\right]\\
&+\lambda_{\mathrm{reg}}\|\mathbf w\|_2^2,
\end{aligned}
\label{eq:ps2p_ridge_fit}
\end{equation}
with $\lambda_{\mathrm{cell}}=1$ and $\lambda_{\mathrm{reg}}=10^{-6}$.
The cell term penalizes errors in the relative scores of patches
that compete for the same anchor. At inference, the fitted weights
and bias score a new image without requiring a question or an
answer-loss gradient.

\paragraph{Spatial selection.}
We select the highest-scoring patch in each of $M$ disjoint spatial
cells, then fill the remaining $K_1-M$ slots with the highest-scoring
unselected patches across the grid. The resulting set $\mathcal R$
contains $K_1$ representatives, where $M\leq K_1\leq N$.

\paragraph{Gated local merging.}
The arrows on the right of Fig.~4(b) show how an unselected patch
can contribute to a representative in its own cell. For each
unselected patch $i$, we find the representative $j^\star(i)$ in
that cell with the highest cosine similarity, computed from the
original normalized features $\mathbf u_i$ and $\mathbf u_j$.
We break ties by the smallest representative index and assign $i$
to $j^\star(i)$ only if
$\mathbf u_i^\top\mathbf u_{j^\star(i)}\geq\tau_{K_1}$.
For each $K_1<N$, we set $\tau_{K_1}$ to the median of these maximum
similarities over unselected patches from 128 separate unlabeled
images. For a representative $j$ with a nonempty set of accepted
neighbors $\mathcal S_j$, we update its embedding as
\begin{equation}
\widetilde{\mathbf h}_j=(1-\beta)\mathbf h_j
+\frac{\beta}{|\mathcal S_j|}\sum_{i\in\mathcal S_j}\mathbf h_i,
\label{eq:ps2p_merge}
\end{equation}
where $\beta=0.1$. If $\mathcal S_j=\varnothing$, we use
$\widetilde{\mathbf h}_j=\mathbf h_j$. The resulting $K_1$
representatives enter the decoder in their original patch-index order.

\subsection{Prompt-Guided Pruning}
\label{sec:ps2p_stage2}

As shown in Fig.~4(a), the first $\ell^\star$ decoder blocks process
all $K_1$ representatives together with the prompt. Fig.~4(c) shows
how Stage~2 uses the prompt to select the visual states passed to
the remaining blocks. Each row in the illustrated attention matrix
corresponds to a prompt position after the image, and each column
corresponds to one of the $K_1$ visual states. Reading down a column
therefore shows how much attention different prompt positions assign
to the same visual state.

At block $\ell^\star$, let $A^{(\ell^\star)}_{h,t,j}$ denote the
attention probability from prompt position $t$ to visual state $j$
in head $h$, normalized over all causally visible keys. The bars
in Fig.~4(c) summarize each visual state's attention by averaging
over the $H$ heads and the post-image prompt positions
$\mathcal T_{\mathrm{post}}$. We retain the $K_2$ states with the
highest mean attention:
\begin{equation}
s_j(I,q)=
\frac{\sum_{h=1}^{H}\sum_{t\in\mathcal T_{\mathrm{post}}}
A^{(\ell^\star)}_{h,t,j}}{H|\mathcal T_{\mathrm{post}}|},
\qquad
\mathcal R_2=\operatorname{TopK}_{j\in\mathcal R}
\big(s_j(I,q),K_2\big).
\label{eq:ps2p_semantic_score}
\end{equation}

Before block $\ell^\star+1$, we gather the $K_2$ selected visual
states and all text and special-token states in their original
relative order. Decoding reuses the resulting layer-wise KV caches.
During prefill, the first $\ell^\star$ blocks process $K_1$ visual
states and the remaining $L-\ell^\star$ blocks process $K_2$, giving
a mean visual-token budget of
\begin{equation}
B=\frac{\ell^\star K_1+(L-\ell^\star)K_2}{L}.
\label{eq:ps2p_budget}
\end{equation}
In our experiments, we use $B$ to compare pruning schedules that
allocate the same average number of visual tokens per block at
different decoder depths.

%%%%%%%%%%%%%%%%%%%%%%%%%%%%%%%

% Float spacing for the six experimental tables.
\setcounter{topnumber}{3}
\setcounter{bottomnumber}{2}
\setcounter{totalnumber}{4}
\setlength{\textfloatsep}{8pt plus 2pt minus 2pt}
\setlength{\intextsep}{8pt plus 2pt minus 2pt}
\setlength{\floatsep}{6pt plus 2pt minus 2pt}

\section{Experiments}

\noindent\textbf{Models and benchmarks.}
We evaluate Ps$^2$P on an NVIDIA GeForce RTX 5090 using frozen
LLaVA-1.5-7B~\cite{liu2024improved} and
LLaVA-NeXT-7B~\cite{liu2024llavanext}. We evaluate both backbones on
GQA~\cite{hudson2019gqa}, MMBench~\cite{liu2024mmbench},
MME~\cite{fu2025mme}, TextVQA~\cite{singh2019textvqa},
POPE~\cite{li2023evaluating}, and ScienceQA~\cite{lu2022learn} using
standard evaluation protocols. For LLaVA-1.5-7B, we also evaluate
VQAv2~\cite{goyal2017making} and seven grounding splits across
RefCOCO, RefCOCO+, and RefCOCOg~\cite{yu2016modeling,mao2016generation}.

\noindent\textbf{Pruning configurations.}
For image understanding, Stage~2 prunes after block~12 on both
backbones. On LLaVA-1.5-7B, the $K_1\!\to\!K_2$ schedules
$208\!\to\!80$, $104\!\to\!40$, and $67\!\to\!11$ yield mean budgets
of $B=128$, $64$, and $32$, respectively, as defined in
Eq.~\ref{eq:ps2p_budget}. On LLaVA-NeXT-7B, the schedules
$520\!\to\!200$ and $260\!\to\!100$ yield $B=320$ and $160$,
respectively. For grounding on LLaVA-1.5-7B, Stage~2 prunes after
block~16 at $B=128$ and $64$, matching N\"uwa's pruning
depth~\cite{huang2026nuwa}.

\noindent\textbf{Baselines and metrics.}
We use published results for FastV \cite{chen2024fastv}, PyramidDrop \cite{xing2025pyramiddrop}, SparseVLM \cite{zhang2025sparsevlm}, VisionZip \cite{yang2025visionzip},
VisPruner \cite{zhang2025vispruner}, and N\"uwa \cite{huang2026nuwa} on the same backbones at matching reported token
budgets.
To compute Avg., we divide each benchmark or split score by the
corresponding dense-model score and report the arithmetic mean of
these ratios as a percentage.

\subsection{Main Results}

Table~\ref{tab:main_results} shows that Ps$^2$P achieves the highest
normalized average among the compared pruning methods at all three
budgets on LLaVA-1.5-7B. It retains 98.1\%, 95.8\%, and 92.4\% of
dense-model performance at $B=128$, $B=64$, and $B=32$, respectively.
At $B=64$, Ps$^2$P achieves the best score on six of seven benchmarks while reducing the
mean visual-token count per decoder block by 88.9\%. These results
show that Ps$^2$P can maintain strong visual question answering
performance even under substantial token compression.

\begin{table}[!t]
\caption{Performance on LLaVA-1.5-7B by mean token budget. \textbf{Best} and \underline{second-best} scores are marked.}
\label{tab:main_results}
\centering
\footnotesize
\setlength{\tabcolsep}{3pt}
\renewcommand{\arraystretch}{0.95}
\begin{tabular*}{0.95\linewidth}{@{\extracolsep{\fill}}l*{8}{c}@{}}
\toprule
\textbf{Method}
& \textbf{GQA} & \textbf{MMB} & \textbf{MME} & \textbf{VQAv2}
& \textbf{TextVQA} & \textbf{POPE} & \textbf{SQA} & \textbf{Avg.} \\
\midrule
Vanilla & 61.9 & 64.7 & 1862
& 78.5 & 58.2 & 85.9 & 69.5 & 100.0\% \\

\midrule
\multicolumn{9}{c}{\textbf{Token budget 128}\;$\downarrow 77.8\%$} \\
\midrule
FastV & 49.6 & 56.1 & 1490
& 61.8 & 50.6 & 59.6 & 60.2 & 81.2\% \\
PDrop & 56.0 & 61.1 & 1664
& 73.5 & 55.1 & 82.3 & \textbf{69.9} & 94.1\% \\
SparseVLM & 56.0 & 60.0 & 1696
& 73.8 & 54.9 & 80.5 & 67.1 & 93.3\% \\
VisionZip & 57.6 & 62.0 & 1761
& 75.6 & 56.8 & 83.2 & 68.9 & 96.2\% \\
VisPruner & 58.2 & 62.7 & 1794
& \textbf{75.8} & \underline{57.0} & 84.6 & 69.1 & 97.1\% \\
N\"uwa & \textbf{60.2} & \underline{63.4} & \textbf{1828}
& 75.1 & \underline{57.0} & \underline{85.5}
& 67.8 & \underline{97.7\%} \\
\textbf{Ps$^2$P (Ours)} & \underline{59.1}
& \textbf{63.7} & \underline{1815}
& \underline{75.7} & \textbf{57.2} & \textbf{86.7}
& \underline{69.4} & \textbf{98.1\%} \\

\midrule
\multicolumn{9}{c}{\textbf{Token budget 64}\;$\downarrow 88.9\%$} \\
\midrule
FastV & 46.1 & 48.0 & 1256
& 55.0 & 47.8 & 59.6 & 51.1 & 73.0\% \\
PDrop & 41.9 & 33.3 & 1092
& 57.3 & 45.9 & 55.9 & \underline{69.2} & 70.6\% \\
SparseVLM & 53.8 & 60.1 & 1589
& 68.2 & 53.4 & 77.5 & \textbf{69.8} & 90.6\% \\
VisionZip & 55.1 & 60.1 & 1690
& 72.4 & 55.5 & 77.0 & 69.0 & 92.7\% \\
VisPruner & \underline{55.4} & 61.3 & 1689
& 72.7 & \underline{55.8} & 80.4 & 69.1 & 93.8\% \\
N\"uwa & \textbf{58.3} & \underline{62.0} & \underline{1706}
& \underline{72.8} & 54.9 & \underline{83.0}
& 67.5 & \underline{94.6\%} \\
\textbf{Ps$^2$P (Ours)} & \textbf{58.3}
& \textbf{62.5} & \textbf{1750}
& \textbf{73.1} & \textbf{55.9} & \textbf{84.7}
& 68.1 & \textbf{95.8\%} \\

\midrule
\multicolumn{9}{c}{\textbf{Token budget 32}\;$\downarrow 94.4\%$} \\
\midrule
FastV & 41.5 & 37.8 & 1090
& 43.4 & 42.5 & 32.5 & 42.6 & 58.8\% \\
SparseVLM & 48.3 & 51.4 & 1290
& 58.6 & 46.1 & 67.9 & 57.3 & 77.4\% \\
VisionZip & 51.8 & 57.7 & 1536
& 67.1 & \underline{53.1} & 68.7
& \underline{68.8} & 87.3\% \\
VisPruner & \underline{52.2} & \underline{58.4} & \underline{1567}
& \underline{67.7} & \textbf{53.9} & \underline{72.7}
& \textbf{69.2} & \underline{88.8\%} \\
\textbf{Ps$^2$P (Ours)} & \textbf{54.0}
& \textbf{61.3} & \textbf{1693}
& \textbf{69.4} & 52.5 & \textbf{83.4}
& 68.4 & \textbf{92.4\%} \\
\bottomrule
\end{tabular*}
\end{table}

Visual grounding requires precise localization, so aggressive pruning
can remove spatial cues needed to identify the target object. Table~3
shows that Ps$^2$P leads on all seven RefCOCO-series splits at $B=128$,
retaining 86.4\% of dense-model performance and exceeding N\"uwa by
11.2 percentage points in normalized average. The largest split-level
gain is 6.65 points on RefCOCO+ testB. At $B=64$, Ps$^2$P still leads
on four of seven splits, showing that it remains competitive for
visual grounding even under tighter token budgets.
Table~\ref{tab:ps2p_component_ablation} shows that replacing the Stage~1
ridge scorer with [CLS] attention or removing Stage~2 lowers grounding
scores at this budget, indicating that both stages contribute to
localization performance.

\begin{table}[!htb]
\centering
\caption{Visual grounding on LLaVA-1.5-7B. \textbf{Best} and \underline{second-best} scores are marked.}
\label{tab:grounding}
\footnotesize
\setlength{\tabcolsep}{3pt}
\renewcommand{\arraystretch}{0.95}
\begin{tabular*}{0.95\linewidth}{@{\extracolsep{\fill}}l*{8}{c}@{}}
\toprule
\multirow{2}{*}{Method}
& \multicolumn{2}{c}{RefCOCO}
& \multicolumn{3}{c}{RefCOCO+}
& \multicolumn{2}{c}{RefCOCOg}
& \multirow{2}{*}{Avg.} \\
\cmidrule(lr){2-3}
\cmidrule(lr){4-6}
\cmidrule(lr){7-8}
& test & val & testA & testB & val & test & val & \\
\midrule
Vanilla
& 58.30 & 56.42 & 59.43 & 38.88
& 46.32 & 48.50 & 48.82 & 100.0\% \\
\midrule
\multicolumn{9}{c}{\textit{128 visual tokens}} \\
\midrule
FastV
& 10.34 & 10.13 & 8.53 & 9.83
& 8.16 & 8.87 & 9.10 & 18.6\% \\
SparseVLM
& 6.27 & 6.17 & 5.79 & 4.22
& 9.85 & 6.35 & 6.47 & 12.8\% \\
VisionZip
& 4.49 & 4.11 & 4.06 & 4.86
& 3.88 & 3.50 & 3.48 & 8.1\% \\
N\"uwa
& \underline{45.09} & \underline{43.69}
& \underline{42.63} & \underline{28.98}
& \underline{35.32} & \underline{36.59}
& \underline{36.00} & \underline{75.2\%} \\
\textbf{Ps$^2$P (Ours)}
& \textbf{48.92} & \textbf{47.36}
& \textbf{49.13} & \textbf{35.63}
& \textbf{40.92} & \textbf{43.00}
& \textbf{41.93} & \textbf{86.4\%} \\
\midrule
\multicolumn{9}{c}{\textit{64 visual tokens}} \\
\midrule
FastV
& 2.73 & 2.01 & 1.17 & 1.02
& 2.41 & 2.19 & 2.01 & 3.8\% \\
SparseVLM
& 1.04 & 1.01 & 0.96 & 1.28
& 0.96 & 0.61 & 0.66 & 1.9\% \\
VisionZip
& 4.04 & 3.81 & 3.73 & 3.86
& 3.50 & 3.38 & 3.21 & 7.3\% \\
N\"uwa
& \underline{29.43} & \textbf{28.60}
& \textbf{28.22} & \underline{17.47}
& \textbf{22.22} & \underline{21.81}
& \underline{21.42} & \underline{47.2\%} \\
\textbf{Ps$^2$P (Ours)}
& \textbf{29.60} & \underline{27.00}
& \underline{26.90} & \textbf{19.60}
& \underline{21.70} & \textbf{22.80}
& \textbf{23.30} & \textbf{48.0\%} \\
\bottomrule
\end{tabular*}
\end{table}

On LLaVA-NeXT-7B, Ps$^2$P achieves the highest normalized average
among the compared methods at both budgets in Table~\ref{tab:llava_next}. It retains
97.2\% of dense-model performance at $B=320$ and 93.2\% at $B=160$,
leading on MMBench, MME, and ScienceQA at both budgets.

\noindent\textbf{Computational efficiency.}
We profile fixed-length TextVQA generation in FP16 with batch size~1
and 32 generated tokens per image. At $B=64$, Table~5 shows that
Ps$^2$P reduces forward computation from 9.71 to 2.85 TFLOPs and
prefill KV-cache storage by 73.5\% relative to dense inference.

\begin{table}[!htb]
\centering
\caption{Performance on LLaVA-NeXT-7B at two visual-token budgets. \textbf{Best} and \underline{second-best} scores are marked.}
\label{tab:llava_next}
\footnotesize
\setlength{\tabcolsep}{3pt}
\renewcommand{\arraystretch}{0.95}
\begin{tabular*}{0.95\linewidth}{@{\extracolsep{\fill}}l*{7}{c}@{}}
\toprule
Method & GQA & MMB & MME & TextVQA & POPE & SQA & Avg. \\
\midrule
Vanilla
& 64.2 & 67.9 & 1846 & 61.3 & 86.3 & 70.2 & 100\% \\
\midrule
\multicolumn{8}{c}{\textit{320 visual tokens}} \\
\midrule
SparseVLM
& 57.7 & \underline{63.2} & 1685
& 55.9 & 82.2 & 67.3 & 92.8\% \\
VisionZip
& 59.2 & 63.1 & 1702
& \underline{58.9} & 82.1 & 67.3 & 94.1\% \\
N{\"u}wa
& \textbf{62.3} & \underline{63.2} & \underline{1813}
& 58.5 & \textbf{86.0} & \underline{68.2} & \underline{96.8\%} \\
\textbf{Ps$^2$P (Ours)}
& \underline{60.1} & \textbf{67.4} & \textbf{1820}
& \textbf{59.2} & \underline{84.2} & \textbf{68.3} & \textbf{97.2\%} \\
\midrule
\multicolumn{8}{c}{\textit{160 visual tokens}} \\
\midrule
SparseVLM
& 51.2 & 52.1 & 1542
& 46.4 & 72.7 & 67.5 & 82.7\% \\
VisionZip
& 55.5 & 60.1 & 1628
& \underline{56.2} & 74.8 & \underline{68.3} & 89.8\% \\
N{\"u}wa
& \textbf{60.0} & \underline{60.4} & \underline{1684}
& \textbf{56.3} & \textbf{83.0} & 67.5 & \underline{93.0\%} \\
\textbf{Ps$^2$P (Ours)}
& \underline{57.3} & \textbf{65.5} & \textbf{1719}
& 55.1 & \underline{80.3} & \textbf{68.5} & \textbf{93.2\%} \\
\bottomrule
\end{tabular*}
\end{table}

\begin{table}[!htb]
\centering
\caption{Computational efficiency of Ps$^2$P on
LLaVA-1.5-7B. \textbf{Best} scores are marked.}
\label{tab:efficiency}
\footnotesize
\setlength{\tabcolsep}{3pt}
\begin{tabular}{lcccc}
\toprule
Method &
Avg. Tokens $\downarrow$ &
FLOPs (TF) $\downarrow$ &
Prefill (ms) $\downarrow$ &
KV Cache (MiB) $\downarrow$ \\
\midrule
Dense LLaVA & 576 & 9.71 & 34.46 & 348.19 \\
Ps$^2$P (Ours)  & 64  & 2.85 & 17.54 & 92.19 \\
Ps$^2$P (Ours)  & \textbf{32} &
\textbf{2.43} & \textbf{17.40} & \textbf{76.19} \\
\bottomrule
\end{tabular}
\end{table}

\subsection{Ablation Study}

\noindent\textbf{Component analysis.}
Table~\ref{tab:ps2p_component_ablation} evaluates the contribution of
each component at $B=64$. Replacing the Stage~1 ridge scorer with
[CLS] attention lowers GQA accuracy by 2.7 points and grounding
scores by 8.5 points on RefCOCO and 7.3 points on RefCOCOg.
Removing Stage~2 lowers TextVQA accuracy by 4.7 points and reduces
RefCOCO and RefCOCOg scores by 19.7 and 17.5 points, respectively.

\begin{table}[!htb]
\centering
\caption{Component ablations on LLaVA-1.5-7B at $B=64$. \textbf{Best} and \underline{second-best} scores are marked}
\label{tab:ps2p_component_ablation}
\footnotesize
\setlength{\tabcolsep}{2.5pt}
\renewcommand{\arraystretch}{0.95}
\begin{tabular}{@{}lcccrrrrr@{}}
\toprule
Stage~1 scorer & Spatial & Merge & Stage~2
& GQA & TextVQA & MME & RefCOCO & RefCOCOg \\
\midrule
$[CLS]$ Attention
& $\checkmark$ & $\checkmark$ & $\checkmark$
& 55.6 & \underline{54.8} & 1724 & 21.1 & 15.5 \\
Projected $\ell_2$ norm
& $\checkmark$ & $\checkmark$ & $\checkmark$
& 42.7 & 44.0 & 923 & 0.4 & 0.1 \\
Ridge Selection
& $\times$ & $\checkmark$ & $\checkmark$
& 54.4 & 53.7 & 1721 & \underline{24.8} & \underline{20.1} \\
Ridge Selection
& $\checkmark$ & $\times$ & $\checkmark$
& \underline{55.8} & 54.0 & \underline{1740} & 24.5 & 19.5 \\
Ridge Selection
& $\checkmark$ & $\checkmark$ & $\times$
& 54.2 & 51.2 & 1619 & 9.9 & 5.3 \\
\midrule
\textbf{Full Ps$^2$P (Ridge)}
& $\checkmark$ & $\checkmark$ & $\checkmark$
& \textbf{58.3} & \textbf{55.9} & \textbf{1750}
& \textbf{29.6} & \textbf{22.8} \\
\bottomrule
\end{tabular}
\end{table}

\noindent\textbf{Stage~2 pruning depth.}
Table~\ref{tab:stage2_depth} compares four pruning depths at matched
mean budgets, with $K_1$ and $K_2$ adjusted for each depth.
Block~12 gives the highest score in five of six benchmark--budget
combinations. On GQA at $B=32$, block~24 scores 0.59 points higher
than block~12. On TextVQA at the same budget, the configurations
at blocks~12 and~24 use 64 and 36 spatial anchors, respectively,
so this comparison reflects differences in both pruning depth and
token allocation.

\begin{table}[!htb]
\centering
\caption{Effect of Stage~2 pruning depth on LLaVA-1.5-7B. \textbf{Best} and \underline{second-best} scores are marked.}
\label{tab:stage2_depth}
\footnotesize
\setlength{\tabcolsep}{3pt}
\renewcommand{\arraystretch}{0.95}
\begin{tabular*}{0.85\linewidth}{@{\extracolsep{\fill}}l*{6}{r}@{}}
\toprule
& \multicolumn{3}{c}{$B=64$ ($\downarrow$ 88.9\%)}
& \multicolumn{3}{c}{$B=32$ ($\downarrow$ 94.4\%)} \\
\cmidrule(lr){2-4}\cmidrule(lr){5-7}
\textbf{Layer} & \textbf{GQA} & \textbf{MME} & \textbf{TextVQA}
& \textbf{GQA} & \textbf{MME} & \textbf{TextVQA} \\
\midrule
2  & 42.2 & 1277 & 51.4
   & 39.6 & 1011 & 45.2 \\
6  & 52.9 & 1520 & \underline{53.5}
   & 46.3 & 1281 & 49.2 \\
12 & \textbf{58.3} & \textbf{1750} & \textbf{55.9}
   & \underline{54.0} & \textbf{1693} & \textbf{52.5} \\
24 & \underline{56.5} & \underline{1684} & 53.1
   & \textbf{54.6} & \underline{1592} & \underline{50.1} \\
\bottomrule
\end{tabular*}
\end{table}

\FloatBarrier

\section{Conclusion}
In this paper, we find that an image-only ridge scorer trained on
answer-loss gradients retains more gradient mass than [CLS] attention
or feature norm under the same spatial rule. For the same image,
selecting patches for the current question yields higher VQAv2
accuracy than selecting for another question. Ps$^2$P combines
gradient-supervised spatial selection and local merging with
question-guided refinement. At $B=32$, it retains 92.4\% of dense
LLaVA-1.5-7B performance on average across seven benchmarks. It also
leads the compared methods at both LLaVA-NeXT-7B budgets on normalized
average. At $B=64$, profiled TextVQA FLOPs fall by 70.6\% and prefill
KV-cache storage by 73.5\%. Grounding retention drops from 86.4\%
at $B=128$ to 48.0\% at $B=64$.
% ---- Bibliography ----
%
% BibTeX users should specify bibliography style 'splncs04'.
% References will then be sorted and formatted in the correct style.
%
% Keep the LNCS reference type size and all bibliographic fields.
\AddToHook{env/thebibliography/begin}{\linespread{0.95}\selectfont}
\bibliographystyle{splncs04}
\bibliography{ps2p_references_short}
\end{document}